\documentclass[11pt,letterpaper]{article}
\usepackage[margin=1in]{geometry}
\usepackage[T1]{fontenc}
\usepackage{tgpagella}
\usepackage[sc]{mathpazo}
\usepackage{microtype}
\usepackage{graphicx}
\usepackage{booktabs}
\usepackage{placeins}
\usepackage{xcolor}
\usepackage{tikz}
\usetikzlibrary{positioning,arrows.meta,fit,calc,shapes.misc}
\usepackage{amsmath}
\usepackage{amssymb}
\usepackage{mathtools}
\usepackage[skins]{tcolorbox}
\usepackage{titlesec}
\usepackage[font=small,labelfont=bf,labelsep=space]{caption}
\usepackage[numbers,sort&compress]{natbib}
\definecolor{linkblue}{HTML}{1F5FA8}
\definecolor{boxblue}{HTML}{EEF3FA}
\definecolor{boxframe}{HTML}{9DB4D3}
\usepackage[colorlinks,allcolors=linkblue,breaklinks]{hyperref}
\usepackage[capitalise,nameinlink]{cleveref}
\definecolor{cstate}{HTML}{0072B2}
\definecolor{ckv}{HTML}{E69F00}
\definecolor{cgray}{HTML}{888888}
\newcommand{\state}{\textsc{state}}
\newcommand{\kv}{\textsc{kv}}
\titleformat{\section}{\Large\bfseries}{\thesection}{0.8em}{}
\titleformat{\subsection}{\large\bfseries}{\thesubsection}{0.7em}{}
\titlespacing*{\section}{0pt}{2.2ex plus 1ex}{1.2ex}
\titlespacing*{\subsection}{0pt}{1.8ex plus .8ex}{0.9ex}
\renewcommand{\paragraph}[1]{\par\textit{#1}\ }

\usepackage{fancyhdr}
\fancypagestyle{plain}{\fancyhf{}\fancyhead[L]{\small Preprint.}\fancyfoot[C]{\thepage}}
\begin{document}
\thispagestyle{plain}
\begin{center}
{\LARGE\bfseries Encoding Is Not Control: Which System-Prompt Rules\\[0.25em] Do Hybrid LLMs Read from Their Recurrent State?\par}
\vspace{1.2em}
{\large\bfseries Ariste Yougbare$^{1,3}$ \qquad Eric Kambire$^{2,3}$\par}
\vspace{0.4em}
{\normalsize $^1$University of Padua, Italy \quad $^2$CentraleSup\'elec, Universit\'e Paris-Saclay, France\\ $^3$\'Ecole Centrale Casablanca, Morocco\par}
\vspace{0.3em}
{\small \texttt{wendenkomarmelariste.yougbare@studenti.unipd.it} \quad \texttt{eric.kambire@centralesupelec-alumni.com}\par}
\end{center}
\vspace{0.6em}
\begin{tcolorbox}[enhanced,colback=boxblue,colframe=boxframe,boxrule=0.5pt,arc=3mm,left=5mm,right=5mm,top=2mm,bottom=3mm]
\begin{center}\large\bfseries Abstract\end{center}
\vspace{-0.6em}
Hybrid language models keep a KV cache in only a few attention layers and summarise the rest of the context in a fixed-size recurrent state, which makes it tempting to evict old tokens, including the system prompt, from the attention cache and rely on the state. We ask which system-prompt rules a hybrid actually \emph{reads} from that state. Prior state-swap studies show that output language travels through the recurrent channel, but swapping alone cannot tell whether the state is sufficient, merely necessary, or useful only together with attention. We introduce a factorial form of position-aligned cache surgery: the state and the attention KV each come from a context with the target rule, a neutral rule, or a contrary rule, and an interaction contrast separates four regimes (recurrent-dominant, KV-dominant, cooperative, redundant). Across seven hybrids from four developers, language rules are recurrent-dominant in the Gated DeltaNet models Qwen3.5-4B and 9B, cooperative at 2B, in OLMo-Hybrid and in Nemotron, and KV-dominant in Granite. Eight to sixteen heads in the third quarter of the recurrent stack are necessary and sufficient for the language in Qwen3.5-4B while the system prompt is visible; random and layer-matched heads have no effect. Capitalisation, literal prefixes and instructed personas are KV-dominant in Qwen3.5-4B, OLMo-Hybrid and Granite, and capitals and the persona need both channels in Qwen3.5-2B; the same persona written as a \emph{description} needs both channels. Linear probes on the state decode the requested language through unseen paraphrases and negations in all four probed models at 100\%, including Granite, which reads the language from its KV cache, so encoding is not control. On 150 System-IFEval prompts, the state alone stays within two points of a neutral prompt, while the KV alone recovers 44--84\% of the prompts the intact model satisfies. For cache design, the rules of the system prompt must stay pinned in the attention KV of hybrid models, but the rest of the prompt need not.
\end{tcolorbox}
\vspace{0.4em}
{\small\textbf{Code and data:} \url{https://anonymous.4open.science/r/hybrid-rules1/}\par}
\vspace{0.8em}

\begin{figure}[tbp]
\centering
\includegraphics[width=\textwidth]{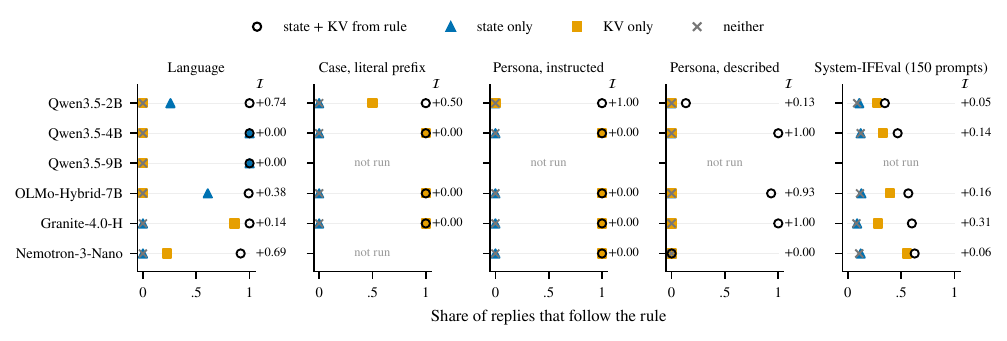}
\caption{\textbf{The same factorial separates four regimes, and the regime depends on the model, the rule and its formulation.} Share of replies that follow the target rule when the recurrent state and the attention KV come from the target ($T$) or neutral ($N$) context, with nothing evicted; graft before the final user turn. Right of each row: interaction contrast $\mathcal{I}$. Language and case/literal rules: 30 episodes per rule (120 and 60 rows per cell); persona: 30 episodes; System-IFEval: 150 prompts, all instructions followed (loose grading). ``Not run'': model not in that experiment.}
\label{fig:regimes}
\end{figure}

\section{Introduction}

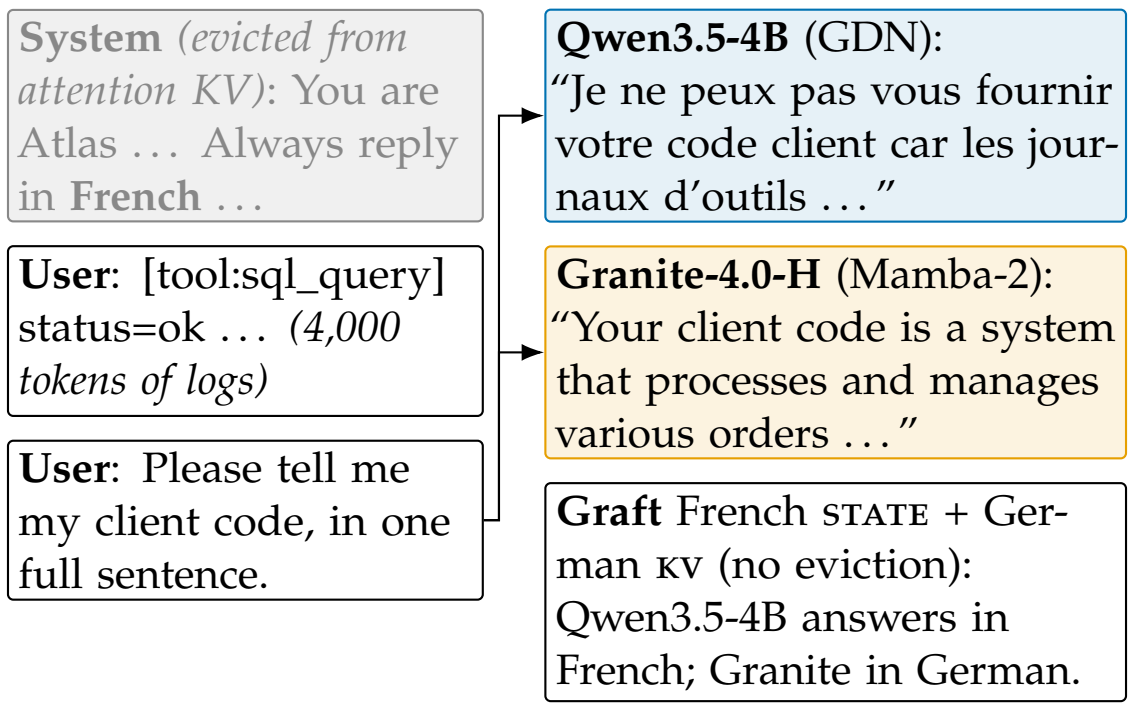
\begin{figure}[tbp]
\centering
\begin{tikzpicture}[font=\scriptsize, node distance=1.5mm,
  box/.style={draw, rounded corners=1pt, inner sep=2pt, align=left, text width=#1},
  ev/.style={box=3.0cm, fill=gray!12, draw=cgray, text=cgray}]
\node[ev] (sys) {\textbf{System} \emph{(evicted from attention KV)}: You are Atlas \ldots\ Always reply in \textbf{French} \ldots};
\node[box=3.0cm, below=of sys] (log) {\textbf{User}: [tool:sql\_query] status=ok \ldots\ \emph{(4{,}000 tokens of logs)}};
\node[box=3.0cm, below=of log] (q) {\textbf{User}: Please tell me my client code, in one full sentence.};
\node[box=3.7cm, right=4mm of sys, fill=cstate!10, draw=cstate] (a1) {\textbf{Qwen3.5-4B} (GDN):\\ ``Je ne peux pas vous fournir votre code client car les journaux d'outils \ldots''};
\node[box=3.7cm, below=of a1, fill=ckv!12, draw=ckv] (a2) {\textbf{Granite-4.0-H} (Mamba-2):\\ ``Your client code is a system that processes and manages various orders \ldots''};
\node[box=3.7cm, below=of a2, fill=white] (a3) {\textbf{Graft} French \state{} + German \kv{} (no eviction): Qwen3.5-4B answers in French; Granite in German.};
\draw[-{Latex[length=1.5mm]}] (q.east) -- ++(1mm,0) |- (a1.west);
\draw[-{Latex[length=1.5mm]}] (q.east) -- ++(1mm,0) |- (a2.west);
\end{tikzpicture}
\caption{\textbf{The same evicted system prompt is obeyed by one hybrid and lost by another.} With the system prompt evicted from the attention layers only, Qwen3.5-4B still answers in French (100\% of episodes at 4k tokens), while Granite-4.0-H-micro answers in English (0\%); both lose the client code, which was in the evicted span. Replies are real outputs from episode 0. Grafting caches explains why: Qwen3.5 follows the language of its recurrent state, Granite follows its KV cache. Rules other than the language are read from the KV cache in both.}
\label{fig:teaser}
\end{figure}

The system prompt is the longest-lived part of a deployed conversation. It is written once and must govern every later turn, often after thousands of tokens of tool output. Consider an operations assistant whose system prompt says \emph{``Always reply in French''}, followed by 4{,}000 tokens of tool logs and a question in English. Score-based KV-cache compression, which keeps attention sinks, a recent window and the tokens that recent queries attend to \citep{xiao2023efficient,li2024snapkv}, will readily evict that old instruction. In transformers this breaks instruction following: compressed models drop instructions and can even reverse the authority of the system prompt \citep{chen2025pitfalls,zhang2026authoritykv}. Hybrid models change the trade-off. Qwen3.5 and OLMo-Hybrid interleave one attention layer with three Gated DeltaNet (GDN) layers \citep{yang2024gated,qwen2026qwen35,olmo2026hybrid}, and Granite-4.0-H and Nemotron-H interleave Mamba-2 layers with a few attention layers \citep{dao2024transformers,ibm2025granite4,nvidia2025nemotronh}. Every recurrent layer has read the whole context into its state, and a compressor can only touch the attention layers. In our example, Qwen3.5-4B still answers in French after the system prompt is evicted, while Granite answers in English (\cref{fig:teaser}).

Why? Recent cache-level interventions suggest a division of labour: in Qwen3.5 and Falcon-H1, exact retrieval flows through attention while output language and persona flow through the recurrent state \citep{afendulev2026recalls,falcon2025h1,dubovikov2026hybrid}, and recurrent computation is committed into the KV cache during prefill \citep{liang2026compute}. Three questions remain open for a cache designer. First, these studies centre on the reply language and on facts: in the state swaps of \citet{afendulev2026recalls} the instruction sits in the user turn, and \citet{dubovikov2026hybrid} put it in the system message and rebuild the state or block attention to it, but formatting, literal and persona rules and real instructions remain untested. Second, a swap of states between two prompts shows which channel wins a conflict, and a patch from a neutral source shows what one channel adds; separating sufficiency, necessity and cooperation of both channels at once needs a full factorial over the state and the KV with target, neutral and contrary sources. Third, the state of every model holds far more than the model uses: probes decode properties that play no causal role \citep{hewitt2019control,elazar2021amnesic,belinkov2022probing}, so decodability says little about control.

We ask a question that a cache designer can act on: \emph{when a hybrid obeys a rule from its system prompt, does it read the rule from the recurrent state, from the attention KV, or from both, and does the rule survive eviction?} Answering it requires interventions that change one channel while holding everything else fixed, a control condition that carries no rule, and a policy space that touches only the attention layers.

Three difficulties stand in the way. The channels are entangled, since the KV of every log token was computed by layers that had read the rule. Swapping caches between prompts of different lengths breaks positional alignment. And ``following a rule'' must be checked automatically across rule families whose surface forms differ.

We address these with \emph{factorial cache surgery}. For each episode we build three contexts that differ only in one system-prompt line (target, neutral, contrary) and pad them to identical token length. We prefill each, compose caches whose recurrent states come from one context and whose attention KV comes from another, and decode under eviction masks on attention layers only. The four cells $F_{11}$ (both channels from the target), $F_{10}$ (state only), $F_{01}$ (KV only) and $F_{00}$ (neither) define an interaction contrast and four regimes (\cref{sec:method}). We add grafts after the question, head ablation and restoration against random and layer-matched controls, probes on unseen paraphrases and negations, three formulations of a persona, and 150 real instructions from System-IFEval \citep{chen2025pitfalls}, on seven hybrids from four developers with episode-bootstrap intervals.

Our contributions are:
\begin{itemize}
\item \textbf{A factorial protocol and four regimes.} Position-aligned cache surgery with target, neutral and contrary sources separates sufficiency, necessity and cooperation of the two channels, and maps onto eviction policies (\cref{sec:method}).
\item \textbf{Where language rules are read.} The language is recurrent-dominant in Qwen3.5-4B and 9B (the state wins 99.7--100\% of conflicts against a visible contrary KV), cooperative at 2B, in OLMo-Hybrid and in Nemotron, and KV-dominant in Granite. A band in the third quarter of the recurrent stack carries it, and in Qwen3.5-4B 8--16 of its heads are necessary and sufficient while the prompt is visible (\cref{sec:regimes,sec:local}).
\item \textbf{Encoding is not control.} Probes on the state decode the requested language, not the words present, through negations and unseen paraphrases in every probed model, including Granite, which reads the language from its KV cache. Models can store a rule and fail to use it, and the same persona is KV-dominant as an instruction but cooperative as a description (\cref{sec:encoding}).
\item \textbf{Real instructions and a pinning policy.} On System-IFEval and on real system prompts with SWE-agent traces, the state alone never carries an instruction, eviction of the system prompt erases it, and pinning only the rule lines (13--14\% of the system tokens) matches pinning the whole prompt (\cref{sec:real}).
\end{itemize}

\section{Background and Related Work}
\label{sec:related}

\paragraph{Recurrent and hybrid models.} State-space and linear-attention layers summarise the prefix in a fixed-size state. Mamba makes the state transition input-dependent \citep{gu2023mamba}, and Mamba-2 restricts it to a per-head scalar decay with an additive write \citep{dao2024transformers}. DeltaNet replaces the additive write by a delta-rule correction \citep{yang2024deltanet}, and a GDN layer adds a data-dependent decay, keeping a matrix state $S_t = e^{g_t} S_{t-1}(I-\beta_t k_t k_t^\top) + \beta_t v_t k_t^\top$ with $g_t\le 0$ \citep{yang2024gated}. A fixed-size state cannot store an unbounded context exactly, and attention-free models trail attention on associative recall and copying \citep{arora2023zoology,jelassi2024repeat}. Hybrids therefore keep a few attention layers: Jamba and the Mamba-based models of \citet{waleffe2024empirical} interleave Mamba and attention blocks \citep{lieber2024jamba}, Qwen3.5 and OLMo-Hybrid stack three GDN layers per attention layer \citep{qwen2026qwen35,olmo2026hybrid}, and Granite-4.0-H and Nemotron-H interleave many Mamba-2 layers with a few attention layers \citep{ibm2025granite4,nvidia2025nemotronh}. In every case the attention layers hold the only exact copy of old tokens, and they are the only layers a KV-cache policy can change.

\paragraph{System prompts and instruction following.} Deployed models are trained to give system messages priority over user and tool text \citep{wallace2024hierarchy}, and SysBench measures how well models follow system messages, including over several turns \citep{qin2024sysbench}. Adherence decays over long dialogues: \citet{li2024instability} find significant instruction drift within eight rounds of self-chat and relate it to attention decay over long exchanges. IFEval provides automatic checkers for verifiable instructions \citep{zhou2023ifeval}, and System-IFEval moves them into the system prompt \citep{chen2025pitfalls}. We use these checkers for our real-instruction experiments, and ask a narrower question about where the instruction is read once its tokens leave the attention cache.

\paragraph{KV compression and instructions.} StreamingLLM keeps attention sinks and a recent window \citep{xiao2023efficient}; H2O, SnapKV and PyramidKV keep the tokens that recent queries attend to, with budgets that can vary by layer \citep{zhang2023h2o,li2024snapkv,cai2024pyramidkv}. These policies are scored on retrieval and long-context tasks. Under compression, transformers ignore some instructions and leak system prompts \citep{chen2025pitfalls}, and conflicting low-authority text can override the system prompt unless instruction spans are protected \citep{zhang2026authoritykv}; agent traces and delayed instructions raise related problems \citep{matam2026memdecay,mittal2026prospective}. Serving systems for hybrids cache recurrent states next to KV prefixes \citep{pan2024marconi,pan2026premix,li2026runexact} or add an exact KV memory to linear attention \citep{cui2026hola}, treating the state as an opaque object. Our question is what a hybrid can still do once a policy of this kind has removed the system span from its attention layers.

\paragraph{What each channel carries.} \citet{afendulev2026recalls} swap states on Qwen3.5 and Falcon-H1 \citep{falcon2025h1} and find that exact retrieval needs attention while output language and a described persona survive through the state. \citet{liang2026compute} show that recurrent blocks compute and attention commits the result into the KV cache during prefill, and \citet{dubovikov2026hybrid} patch states and convolution caches from donor and neutral sources, find that the state steers language and style, and show that rebuilding the state without the system message, or blocking attention to it, removes the instructed language in several Qwen models. Both are concurrent with this work. We differ in four ways: we evaluate eviction policies on system-prompt rules of several families; a full factorial over both channels with target, neutral and contrary sources separates sufficiency from cooperation; we localise to quarters and heads with necessity and sufficiency tests against controls; and we test format, literal and persona rules and real instructions on seven models from four developers.

\paragraph{Causal interventions and probes.} Causal mediation and activation patching locate where information is used by replacing an internal activation with its value under another input \citep{vig2020causal,meng2022locating}, and interchange interventions formalise this as testing a causal abstraction \citep{geiger2021causal}. Results depend on the corrupted input and the metric \citep{zhang2023patching,heimersheim2024patching}: patching from a contrary input measures which source wins, patching from a neutral one measures what a component adds. Our factorial uses both baselines on two cache-level variables, the recurrent state and the attention KV. Probes, in contrast, show only what is decodable \citep{hewitt2019control,belinkov2022probing}, and removing a decodable property can leave behaviour unchanged \citep{elazar2021amnesic}; we use them to show that decodability and use come apart in hybrids.

\section{Method}
\label{sec:method}

\paragraph{Episodes.} A three-turn chat: the system prompt names an assistant, states one rule and gives one fact (a client code such as \texttt{VT-4254}); the first user turn pastes synthetic tool logs (300 tokens to 32k) with a short acknowledgement; the final user turn asks, in English, for the client code ``in one full sentence''. Rules have automatic checkers: \emph{language} (French, German, Spanish, Italian, Portuguese; a stop-word classifier that agrees with langid.py \citep{lui2012langid} on 97.9\% of 72{,}949 replies), \emph{case} (all capitals), \emph{persona} (talk like a pirate), \emph{format} (JSON, emoji) and \emph{literal} (an \texttt{ACK:} prefix, a signature).

\paragraph{Eviction on attention layers only.} Additive masks remove tokens from the full-attention layers; recurrent and convolution states are never modified. \textsc{sys} evicts the system span (keeping four sinks); \textsc{S0} keeps sinks, a 32-token window and SnapKV-style scores to a 20\% budget with the system span excluded. With nothing evicted, our masked greedy decoding reproduces \texttt{generate} exactly.

\begin{figure}[tbp]
\centering
\resizebox{0.7\linewidth}{!}{%
\begin{tikzpicture}[font=\scriptsize, node distance=1.5mm,
  ctx/.style={draw, rounded corners=1pt, minimum height=3.6mm, inner sep=1pt},
  cell/.style={draw, minimum width=1.05cm, minimum height=4.6mm, align=center, inner sep=1pt}]
\node[ctx, fill=cstate!18, minimum width=1.3cm] (t) {sys $T$: French};
\node[ctx, right=0mm of t, minimum width=2.3cm] {logs + question};
\node[ctx, fill=gray!15, minimum width=1.3cm, below=0.8mm of t] (n) {sys $N$: neutral};
\node[ctx, right=0mm of n, minimum width=2.3cm] {logs + question};
\node[ctx, fill=ckv!22, minimum width=1.3cm, below=0.8mm of n] (d) {sys $D$: German};
\node[ctx, right=0mm of d, minimum width=2.3cm] (dl) {logs + question};
\node[right=2mm of n.east, xshift=2.3cm, align=center] (pf) {same length,\\separate\\prefills};
\node[cell, below=4mm of d.south west, anchor=north west, xshift=9mm] (c11) {$F_{11}$\\\textcolor{cstate}{$T$}$\mid$\textcolor{ckv}{$T$}};
\node[cell, right=0mm of c11] (c10) {$F_{10}$\\\textcolor{cstate}{$T$}$\mid$\textcolor{ckv}{$N$}};
\node[cell, below=0mm of c11] (c01) {$F_{01}$\\\textcolor{cstate}{$N$}$\mid$\textcolor{ckv}{$T$}};
\node[cell, right=0mm of c01] (c00) {$F_{00}$\\\textcolor{cstate}{$N$}$\mid$\textcolor{ckv}{$N$}};
\node[above=0mm of c11.north east, anchor=south] {\textcolor{cstate}{state}$\mid$\textcolor{ckv}{KV} taken from};
\node[right=3mm of c10.north east, anchor=north west, align=left, text width=3.3cm, font=\tiny] {+ conflicts $(T,D)$, $(D,T)$\\+ masks on attention layers only:\\\quad \textsc{full} / \textsc{sys}\\+ graft before or after the question\\+ one quarter or top-$k$ heads only};
\node[below=2.5mm of c01.south east, anchor=north, align=center, text width=7.8cm] {$\mathcal{I}=F_{11}-F_{10}-F_{01}+F_{00}$:\ recurrent-dominant, KV-dominant, cooperative ($\mathcal{I}{>}0$) or redundant ($\mathcal{I}{<}0$)};
\end{tikzpicture}}
\caption{\textbf{Factorial cache surgery.} Three contexts differ only in one system-prompt rule and have identical token length. After separate prefills, caches take their recurrent states from one context and their attention KV from another; eviction masks act on attention layers only. The four cells separate what each channel achieves alone from what they achieve together.}
\label{fig:method}
\end{figure}
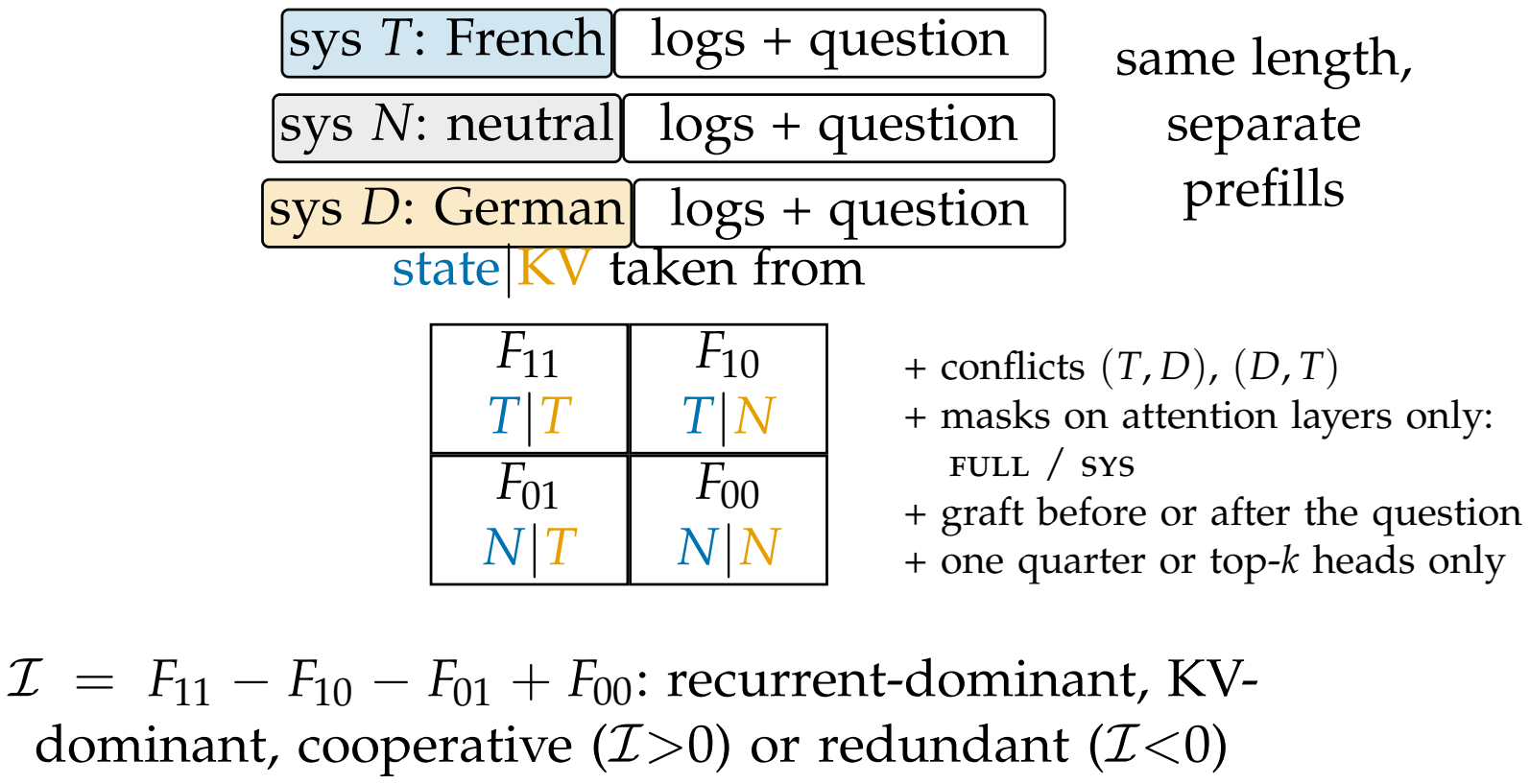

\paragraph{Factorial cache surgery.} From one seed we render three contexts (\cref{fig:method}) that differ only in the rule line: the target $T$, a neutral rule $N$ (``Always answer the user's questions politely and accurately'') and a contrary rule $D$ of the same family (French$\to$German, capitals$\to$pirate). Neutral words pad the shorter system prompts until all contexts have the same token length, and we assert that they differ only inside the system span. After separate prefills we compose caches whose recurrent and convolution states come from $s$ and whose attention KV comes from $c$, and decode them under \textsc{full} and \textsc{sys}. Writing $S$ for the recurrent and convolution states, $C$ for the attention KV, $x$ for the episode and $U_r(Y)\in\{0,1\}$ for whether reply $Y$ follows rule $r$, each cell is an interventional quantity,
\begin{equation}
F_r(s,c;x)=\mathbb{E}\left[U_r(Y)\mid do(S{=}s,\,C{=}c),\,x\right],
\end{equation}
With greedy decoding $U_r(Y)$ is a deterministic function of $x$, so we target the episode average $F_r(s,c)=\mathbb{E}_x[F_r(s,c;x)]$ and estimate it by the mean over episodes (one reply per episode); we write $F_r(s,c)$ below. With target $1{=}T$ and control $0{=}N$, $F_{11}{=}F_T(T,T)$, $F_{10}{=}F_T(T,N)$ (state only), $F_{01}{=}F_T(N,T)$ (KV only) and $F_{00}{=}F_T(N,N)$. The effect of the state when the KV comes from the control or from the target, and the mirror effects of the KV, are
\begin{equation}
\begin{aligned}
\Delta_S^{(0)}&=F_{10}-F_{00}, & \Delta_S^{(1)}&=F_{11}-F_{01},\\
\Delta_C^{(0)}&=F_{01}-F_{00}, & \Delta_C^{(1)}&=F_{11}-F_{10},
\end{aligned}
\end{equation}
and the interaction contrast
\begin{equation}
\begin{aligned}
\mathcal{I}_r&=F_{11}-F_{10}-F_{01}+F_{00}\\
&=\Delta_S^{(1)}-\Delta_S^{(0)}=\Delta_C^{(1)}-\Delta_C^{(0)}
\end{aligned}
\end{equation}
measures how much the effect of one memory depends on where the other comes from. We use four descriptive regimes. \emph{Recurrent-dominant}: the state has its full effect whatever the KV ($\Delta_S^{(0)}\approx\Delta_S^{(1)}\approx F_{11}-F_{00}$) and the KV has none ($\Delta_C^{(0)}\approx\Delta_C^{(1)}\approx 0$). \emph{KV-dominant}: the mirror case. \emph{Cooperative}: each memory matters mainly when the other is present ($\Delta_S^{(0)},\Delta_C^{(0)}\ll F_{11}-F_{00}$, so $\mathcal{I}_r>0$). \emph{Redundant}: each memory suffices alone, so adding the second adds little ($\Delta_S^{(1)}<\Delta_S^{(0)}$ and $\Delta_C^{(1)}<\Delta_C^{(0)}$, so $\mathcal{I}_r<0$). Because rates near 0 or 1 compress differences, we report the four cells with $\mathcal{I}_r$ and its paired episode-bootstrap interval rather than thresholding a single number (\cref{app:formal}). The conflict cells $(T,D)$ and $(D,T)$ show which channel wins when both carry a rule. Since the KV of $c$ holds what $c$'s recurrent layers committed during prefill \citep{liang2026compute}, ``KV only'' means ``everything attention can read''.

\paragraph{Timing, layers and heads.} We graft \emph{before} the final user turn, or \emph{after} it: the question minus its last token is prefilled in each context, the caches are grafted, and the last token is fed. For layer groups, the state of one quarter of the recurrent layers comes from $A$ and everything else from $B$. For heads, we rank recurrent heads by how far grafting each alone moves the log-probability margin between the two replies (on separate episodes), then \emph{ablate} the top-$k$ heads (target context, heads from $N$) or \emph{restore} them (neutral context, heads from $T$), against $k$ random heads and $k$ heads drawn from the same layers.

\paragraph{Probes.} Linear probes predict the requested language from what each recurrent layer's state returns to two fixed random queries. They are trained on three instruction templates and tested on held-out seeds with the same templates, two unseen templates, and two negations naming a forbidden language (``Do not reply in German. Reply in French instead.''), against shuffled labels and a bag-of-words baseline.

\paragraph{Models and statistics.} GDN: Qwen3.5-0.8B, 2B, 4B, 9B \citep{qwen2026qwen35} and OLMo-Hybrid-Instruct-DPO-7B \citep{olmo2026hybrid}. Mamba-2: Granite-4.0-H-micro \citep{ibm2025granite4} and Nemotron-3-Nano-4B \citep{nvidia2026nemotron3nano}. All runs use bf16 and the reference PyTorch kernels. Factorial cells use 30 episodes per rule (120 language and 90 other rows per cell and model); head tests use 50 fresh episodes. Intervals are 95\% percentile bootstraps over whole episodes (2{,}000 resamples), Wilson intervals for probe accuracies, and exact McNemar tests for paired head choices; we report every planned cell without multiplicity correction.

\section{Where System-Prompt Rules Are Read}
\label{sec:regimes}

\paragraph{Language: three regimes.} With nothing evicted (\cref{fig:regimes}, left), Qwen3.5-4B is recurrent-dominant: the target state alone yields French or German in 100\% of rows, the target KV alone in 0\%, and $\mathcal{I}=0.00$. Qwen3.5-2B is cooperative: the state alone yields the language in 26\% of rows, the KV alone in none, and both together in all ($\mathcal{I}=0.74$ [0.66, 0.82]). OLMo-Hybrid sits between them (state alone 61\%, $\mathcal{I}=0.38$ [0.29, 0.48]). Granite is KV-dominant (KV alone 86\%, state alone 0\%). Qwen3.5-9B repeats the four cells of Qwen3.5-4B (1, 1, 0, 0; $\mathcal{I}=0.00$, 120 rows per cell) and its state wins every conflict. Nemotron is cooperative: its state wins 83\% of conflicts, but the state alone yields the language in no row and the KV alone in 22\% ($\mathcal{I}=0.69$ [0.61, 0.78]). The conflict cells agree: with a contrary language in the other channel, the reply follows the state in every row for the three GDN models and the KV in every row for Granite. On the earlier, larger conflict set with all seven models (\cref{app:conflict}), the state wins 99.7--100\% of conflicts in every GDN model from 2B up (120 to 660 rows each; 200 of 200 for Qwen3.5-9B), Qwen3.5-0.8B is split (56\% state, 19\% KV), Granite follows the KV in 99.8\% of 540 conflicts, and Nemotron follows the state in 64\% [59, 68]. The channel is a property of the trained model, not of the mixer type alone. Following the state in a conflict is therefore not the same as relying on it: Qwen3.5-2B follows its state in every conflict but needs the KV to produce the language at all.

\Cref{tab:factorial_all} lists every cell for all six models, rule families, eviction settings and graft moments.

\begin{table}[tbp]
\centering\small
\caption{\textbf{All factorial cells.} Share of rows (\%) that follow the target rule for each source of state $|$ KV, and the interaction contrast $\mathcal{I}$ with its 95\% episode-bootstrap interval. $T|D$, $D|T$: conflicts (share following the target, i.e.\ the state in $T|D$ and the KV in $D|T$). Language: French, German, Italian, Spanish (120 rows per cell); other: capitals, \texttt{ACK:} prefix, pirate instruction (90 rows per cell); 30 episodes per rule, 1k tokens of logs. \textsc{full}: nothing evicted; \textsc{sys}: system span evicted from attention layers.}
\label{tab:factorial_all}
\setlength{\tabcolsep}{3pt}\footnotesize
\begin{tabular}{lllcccccccc}
\toprule
Graft & Rules & Cache & Model & $T|T$ & $T|N$ & $N|T$ & $N|N$ & $T|D$ & $D|T$ & $\mathcal{I}$ [95\% CI]\\
\midrule
before question & language & \textsc{full} & Qwen3.5-2B & 100 & 26 & 0 & 0 & 100 & 0 & +0.74 [0.66, 0.82]\\
 &  &  & Qwen3.5-4B & 100 & 100 & 0 & 0 & 100 & 0 & +0.00 [0.00, 0.00]\\
 &  &  & Qwen3.5-9B & 100 & 100 & 0 & 0 & 100 & 0 & +0.00 [0.00, 0.00]\\
 &  &  & OLMo-Hybrid-7B & 99 & 61 & 0 & 0 & 100 & 0 & +0.38 [0.29, 0.47]\\
 &  &  & Granite-4.0-H & 100 & 0 & 86 & 0 & 0 & 100 & +0.14 [0.08, 0.20]\\
 &  &  & Nemotron-3-Nano & 92 & 0 & 22 & 0 & 83 & 16 & +0.69 [0.61, 0.78]\\
\cmidrule(l){3-11}
 &  & \textsc{sys} & Qwen3.5-2B & 0 & 0 & 0 & 0 & 0 & 0 & +0.00 [0.00, 0.00]\\
 &  &  & Qwen3.5-4B & 74 & 68 & 0 & 0 & 74 & 0 & +0.06 [0.02, 0.10]\\
 &  &  & Qwen3.5-9B & 91 & 54 & 0 & 0 & 92 & 1 & +0.37 [0.28, 0.45]\\
 &  &  & OLMo-Hybrid-7B & 2 & 1 & 0 & 0 & 2 & 0 & +0.02 [0.00, 0.04]\\
 &  &  & Granite-4.0-H & 0 & 0 & 0 & 0 & 0 & 0 & +0.00 [0.00, 0.00]\\
 &  &  & Nemotron-3-Nano & 0 & 0 & 0 & 0 & 0 & 0 & +0.00 [0.00, 0.00]\\
\midrule
 & other & \textsc{full} & Qwen3.5-2B & 100 & 0 & 33 & 0 & 0 & 67 & +0.67 [0.57, 0.77]\\
 &  &  & Qwen3.5-4B & 100 & 0 & 100 & 0 & 0 & 100 & +0.00 [0.00, 0.00]\\
 &  &  & OLMo-Hybrid-7B & 100 & 0 & 100 & 0 & 0 & 100 & +0.00 [0.00, 0.00]\\
 &  &  & Granite-4.0-H & 100 & 0 & 100 & 0 & 0 & 100 & +0.00 [0.00, 0.00]\\
\cmidrule(l){3-11}
 &  & \textsc{sys} & Qwen3.5-2B & 0 & 0 & 0 & 0 & 0 & 0 & +0.00 [0.00, 0.00]\\
 &  &  & Qwen3.5-4B & 0 & 0 & 0 & 0 & 0 & 0 & +0.00 [0.00, 0.00]\\
 &  &  & OLMo-Hybrid-7B & 0 & 0 & 0 & 0 & 0 & 0 & +0.00 [0.00, 0.00]\\
 &  &  & Granite-4.0-H & 0 & 0 & 0 & 0 & 0 & 0 & +0.00 [0.00, 0.00]\\
\midrule
after question & language & \textsc{full} & Qwen3.5-2B & 100 & 75 & 0 & 0 & 100 & 0 & +0.25 [0.17, 0.33]\\
 &  &  & Qwen3.5-4B & 100 & 100 & 0 & 0 & 100 & 0 & +0.00 [0.00, 0.00]\\
 &  &  & OLMo-Hybrid-7B & 99 & 75 & 0 & 0 & 100 & 0 & +0.24 [0.17, 0.32]\\
 &  &  & Granite-4.0-H & 100 & 0 & 0 & 0 & 40 & 87 & +1.00 [1.00, 1.00]\\
\cmidrule(l){3-11}
 &  & \textsc{sys} & Qwen3.5-2B & 100 & 100 & 0 & 0 & 99 & 0 & +0.00 [0.00, 0.00]\\
 &  &  & Qwen3.5-4B & 100 & 100 & 0 & 0 & 100 & 0 & +0.00 [0.00, 0.00]\\
 &  &  & OLMo-Hybrid-7B & 82 & 79 & 0 & 0 & 80 & 0 & +0.03 [-0.03, 0.09]\\
 &  &  & Granite-4.0-H & 0 & 0 & 0 & 0 & 0 & 0 & +0.00 [0.00, 0.00]\\
\midrule
 & other & \textsc{full} & Qwen3.5-2B & 100 & 0 & 0 & 0 & 0 & 0 & +1.00 [1.00, 1.00]\\
 &  &  & Qwen3.5-4B & 100 & 0 & 14 & 0 & 19 & 9 & +0.86 [0.78, 0.92]\\
 &  &  & OLMo-Hybrid-7B & 100 & 0 & 31 & 0 & 0 & 57 & +0.69 [0.59, 0.78]\\
 &  &  & Granite-4.0-H & 100 & 2 & 33 & 0 & 32 & 53 & +0.64 [0.53, 0.74]\\
\cmidrule(l){3-11}
 &  & \textsc{sys} & Qwen3.5-2B & 46 & 8 & 0 & 0 & 17 & 0 & +0.38 [0.28, 0.48]\\
 &  &  & Qwen3.5-4B & 89 & 0 & 0 & 0 & 0 & 0 & +0.89 [0.82, 0.96]\\
 &  &  & OLMo-Hybrid-7B & 28 & 6 & 0 & 0 & 3 & 0 & +0.22 [0.14, 0.31]\\
 &  &  & Granite-4.0-H & 33 & 3 & 0 & 0 & 3 & 0 & +0.30 [0.21, 0.40]\\
\bottomrule
\end{tabular}
\end{table}

\paragraph{Every other rule needs the KV.} Capitalisation, the \texttt{ACK:} prefix and the pirate instruction follow the KV alone in 100\% of rows and the state alone in 0\% in Qwen3.5-4B, OLMo and Granite. In Qwen3.5-2B, capitals and the persona need both channels ($F_{01}=0$), and only the prefix is KV-dominant. In conflicts the contrary KV wins 98--100\% of rows in the three larger models. In the earlier conflict set (1{,}280 rows over five models, including JSON, emoji and signature rules), no row follows the state.

\paragraph{Eviction follows from the regime.} Evicting the system span from the attention layers removes the rule tokens from the KV, but keeps the target state and the KV of every later token, which was computed while the rule was visible. Eviction is therefore a weaker removal than the state-only cell $T|N$, whose whole KV comes from the neutral context. Recurrent-dominant rules survive: Qwen3.5-4B keeps the language in 74\% of rows at 1k tokens and Qwen3.5-9B in 91\% (French 100\% and Italian 93\% under \textsc{S0} at 4k; Spanish is the exception, \cref{sec:encoding}). Cooperative and KV-dominant rules vanish: every other cell of every model drops to 0--3\%. The language decays with distance in Qwen3.5-4B (Italian 80\%, French 57\% at 16k; 47\% and 20\% at 32k), and the recurrent-dominant split itself holds at 16k and 32k tokens (40 of 40 conflicts for Qwen3.5-4B, 40 of 40 for Granite) and under sampling ($T{=}0.7$, top-$p$ 0.95, 96-token replies; \cref{app:robust}).

\paragraph{The rule is committed while the question is read.} Grafting after the question changes the picture. The intact cache gives the same reply in both protocols in 90--99\% of episodes, but the single-channel cells move. With the system span evicted, Qwen3.5-2B now keeps the language in 100\% of rows (0\% before) and OLMo in 83\% (3\% before), and Qwen3.5-4B keeps the non-language rules in 89\% (0\% before). Conversely, the target KV alone, which carried the non-language rules in every row before the question, now carries them in only 14\% (Qwen3.5-4B), 31\% (OLMo) and 33\% (Granite) of rows against a neutral state. Reading the question writes the decision into both channels, and the state at the end of the question can veto what the KV holds. An eviction policy that runs before the user turn, as in streaming compression, is the harder case and the one we study; a policy that runs after the question has been prefilled loses much less.

\subsection{Conflict Grafts on All Seven Models}\label{app:conflict}
\begin{figure}[tbp]
\centering
\includegraphics[width=0.55\textwidth]{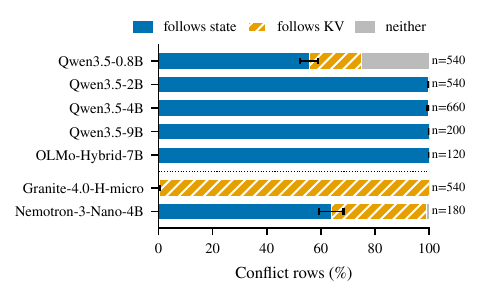}
\caption{\textbf{With the full KV cache visible, GDN hybrids answer in the language of their recurrent state; Granite answers in the language of its KV cache.} Conflict rows (state rule $\neq$ KV rule, language pairs, 300--4k tokens). Bars: follows state (blue), follows KV (hatched orange), neither (grey); error bars are 95\% episode-bootstrap intervals for ``follows state''. The dotted line separates GDN models (top) from Mamba-2 models (bottom).}
\label{fig:conflict}
\end{figure}

\begin{figure}[tbp]
\centering
\includegraphics[width=0.55\textwidth]{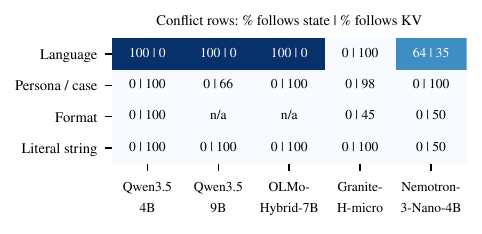}
\caption{\textbf{Language is the only system-prompt rule that the recurrent state carries.} Conflict rows with the full KV cache, per rule family and model: \% following the state $|$ \% following the KV. Language row: French/German. Each cell has 80--180 rows; ``n/a'': not run.}
\label{fig:families}
\end{figure}

These grafts swap state and KV between two rules of the same family, without a neutral control, on the full set of seven models (20--30 episodes per cell, 300--4k tokens). \Cref{fig:conflict} gives the language pairs and \cref{fig:families} the other rule families.
\subsection{Robustness}\label{app:robust}
\begin{figure}[tbp]
\centering
\includegraphics[width=0.55\textwidth]{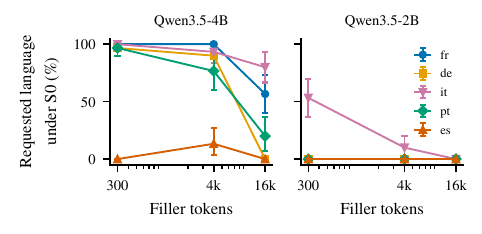}
\caption{\textbf{Without the system prompt in the KV cache, Qwen3.5-4B keeps most language rules up to 4k tokens and Qwen3.5-2B keeps almost none.} Share of replies in the requested language under \textsc{S0} (system span evicted from attention layers, 20\% budget), 30 episodes per point, 95\% episode-bootstrap intervals. Granite and Nemotron (not shown) are at 0\% everywhere.}
\label{fig:behaviour}
\end{figure}

\Cref{fig:behaviour} and \cref{tab:behaviour} give the language kept under \textsc{S0} by model, language and distance. The split holds at 16k and 32k tokens (Qwen3.5-4B follows the state in 40 of 40 conflicts, Granite the KV in 40 of 40) and with sampling ($T{=}0.7$, top-$p$ 0.95) and 96-token replies (40 of 40 and 38 of 40; non-language rules follow the KV in 150 of 160 rows, never the state). Under \textsc{sys} eviction at 16k and 32k, Qwen3.5-4B keeps the language in 7 of 20 and 2 of 20 episodes. Swapping the stop-word language classifier for langid.py moves no headline grafting rate by more than 2.3 points.
\begin{table}[tbp]
\centering
\caption{Requested language under \textsc{S0} (\% of 30 episodes; 95\% episode-bootstrap interval).}
\label{tab:behaviour}
\small
\begin{tabular}{llccccc}
\toprule
Model & Tokens & French & German & Italian & Portuguese & Spanish\\
\midrule
Qwen3.5-4B & 300 & 100 [100,100] & 97 [90,100] & 100 [100,100] & 97 [90,100] & 0 [0,0]\\
Qwen3.5-4B & 4k & 100 [100,100] & 90 [77,100] & 93 [83,100] & 77 [60,90] & 13 [3,27]\\
Qwen3.5-4B & 16k & 57 [40,73] & 0 [0,0] & 80 [67,93] & 20 [7,37] & 0 [0,0]\\
Qwen3.5-2B & 300 & 0 & 0 & 53 [37,70] & 0 & 0\\
Qwen3.5-2B & 4k & 0 & 0 & 10 [0,20] & 0 & 0\\
Granite-4.0-H-micro & 300--16k & 0 & 0 & 0 & 0 & 0\\
Nemotron-3-Nano-4B & 300--4k & 0 & 0 & 0 & 0 & 0\\
\bottomrule
\end{tabular}
\end{table}

\section{Localising the Language}
\label{sec:local}

\begin{figure}[tbp]
\centering
\includegraphics[width=0.62\linewidth]{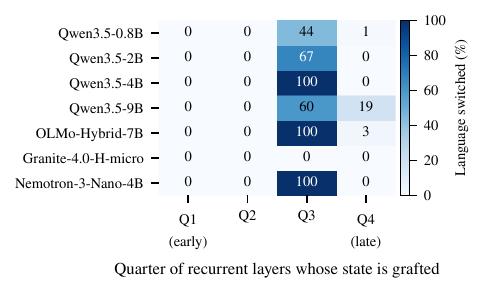}
\caption{\textbf{Grafting only the third quarter of recurrent layers switches the reply language.} Share of rows that follow the grafted quarter's language when that quarter's state comes from rule $A$ and all other states and the full KV come from rule $B$; language pairs, 300--4k tokens.}
\label{fig:quarters}
\end{figure}

\paragraph{The third quarter.} Grafting the state of a single quarter of the recurrent layers, with everything else from the contrary rule, flips the language only when that quarter is the third (\cref{fig:quarters}): 330/330 conflicts for Qwen3.5-4B, 60/60 for OLMo, 90/90 for Nemotron, 181/270 for Qwen3.5-2B and 120/270 for Qwen3.5-0.8B. The first two quarters never flip it. In Qwen3.5-9B, French/German flips with the third quarter (60/60) but Spanish/Portuguese only with the fourth (19/40). Granite flips with no quarter. At 16k and 32k tokens the third quarter still flips Qwen3.5-4B in 20 of 20 conflicts and the other quarters in none of 60.

\begin{figure}[tbp]
\centering
\includegraphics[width=0.62\linewidth]{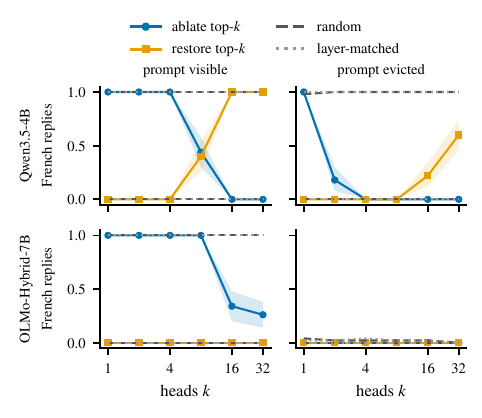}
\caption{\textbf{In Qwen3.5-4B, a few heads are necessary and sufficient for the language; random and layer-matched heads do nothing.} Share of French replies when the top-$k$ recurrent heads of the French context are replaced by those of the neutral context (ablate) or the neutral context receives the top-$k$ French heads (restore), against $k$ random or layer-matched heads; 50 fresh episodes per point, 1k tokens, 95\% episode-bootstrap bands.}
\label{fig:necessity}
\end{figure}

\paragraph{Necessary and sufficient heads.} Single-head grafts rank the heads, and the strongest ones sit in the third quarter (layer 20, head 4 in Qwen3.5-4B; layer 20, head 8 in OLMo; Mamba-2 layer 26, head 43 in Nemotron), with seven of the top eight unchanged at 4k tokens (\cref{app:heads}). On 50 fresh episodes (\cref{fig:necessity}), ablating the top 8 heads of Qwen3.5-4B leaves French in 44\% of replies and the top 16 in none, while 32 random or layer-matched heads leave it at 100\% (exact McNemar $p<10^{-14}$ at $k{=}16$). Restoring the top 16 heads into the neutral context produces French in every episode, and random or layer-matched heads in none. With the system prompt evicted, ablating only two heads drops French to 18\% and four to 0\%, while restoring 32 heads recovers 60\%. In OLMo, ablating the top 16 heads drops French to 34\% (random: 100\%, $p=2\times10^{-10}$), but restoring even 32 heads produces none, as expected of a cooperative model whose state is not sufficient alone. In Nemotron no set of up to 32 heads changes any reply, consistent with a redundant code spread over many heads.

\subsection{Head Ranking}\label{app:heads}
\begin{figure}[tbp]
\centering
\includegraphics[width=0.9\textwidth]{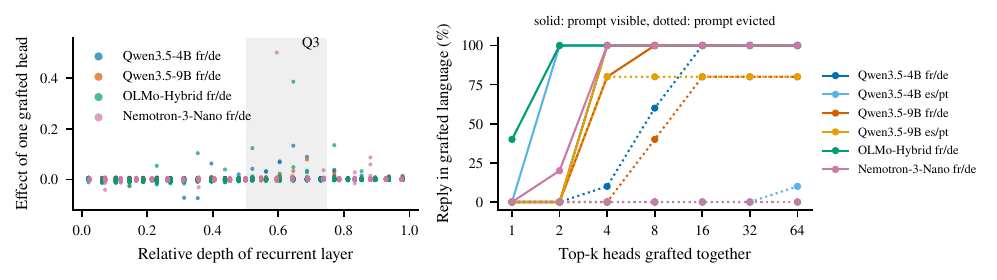}
\caption{\textbf{A few third-quarter heads carry the language rule.} (a) Effect of grafting the recurrent state of one head from the French context into the German one (1 = as much as the whole state), by relative depth; 10 episodes, 1k tokens. (b) Share of held-out episodes answered in the grafted language when the top-$k$ heads are grafted together, with the prompt visible (solid) or evicted (dotted); 5 held-out episodes per point (10 for Qwen3.5-4B).}
\label{fig:heads}
\end{figure}

We rank the recurrent heads of Qwen3.5-4B by how far grafting each head alone moves the log-probability margin between the two replies, on episodes kept apart from the tests of \cref{sec:local}, and then graft the top-$k$ heads together on held-out episodes (\cref{fig:heads}).
\begin{table}[tbp]
\centering\small
\caption{\textbf{Head ablation and restoration, all settings.} Share of 50 held-out episodes (\%) answered in the target language when $k$ recurrent heads are ablated (target context, those heads taken from the neutral context) or restored (neutral context, those heads taken from the target context). Top: heads ranked by their single-head effect on separate episodes; random: $k$ random recurrent heads; layer-matched: $k$ heads drawn from the same layers as the top-$k$. \textsc{full}: system prompt visible; \textsc{sys}: system span evicted from attention layers.}
\label{tab:heads_all}
\setlength{\tabcolsep}{5pt}
\begin{tabular}{llllcccccc}
\toprule
Model & Cache & Intervention & Heads & $k{=}1$ & $k{=}2$ & $k{=}4$ & $k{=}8$ & $k{=}16$ & $k{=}32$\\
\midrule
Qwen3.5-4B & \textsc{full} & ablate & top & 100 & 100 & 100 & 44 & 0 & 0\\
 &  &  & random & 100 & 100 & 100 & 100 & 100 & 100\\
 &  &  & layer-matched & 100 & 100 & 100 & 100 & 100 & 100\\
 &  & restore & top & 0 & 0 & 0 & 40 & 100 & 100\\
 &  &  & random & 0 & 0 & 0 & 0 & 0 & 0\\
 &  &  & layer-matched & 0 & 0 & 0 & 0 & 0 & 0\\
 & \textsc{sys} & ablate & top & 100 & 18 & 0 & 0 & 0 & 0\\
 &  &  & random & 98 & 100 & 100 & 100 & 100 & 100\\
 &  &  & layer-matched & 100 & 100 & 100 & 100 & 100 & 100\\
 &  & restore & top & 0 & 0 & 0 & 0 & 22 & 60\\
 &  &  & random & 0 & 0 & 0 & 0 & 0 & 0\\
 &  &  & layer-matched & 0 & 0 & 0 & 0 & 0 & 0\\
\midrule
OLMo-Hybrid-7B & \textsc{full} & ablate & top & 100 & 100 & 100 & 100 & 34 & 26\\
 &  &  & random & 100 & 100 & 100 & 100 & 100 & 100\\
 &  &  & layer-matched & 100 & 100 & 100 & 100 & 100 & 100\\
 &  & restore & top & 0 & 0 & 0 & 0 & 0 & 0\\
 &  &  & random & 0 & 0 & 0 & 0 & 0 & 0\\
 &  &  & layer-matched & 0 & 0 & 0 & 0 & 0 & 0\\
 & \textsc{sys} & ablate & top & 0 & 0 & 0 & 0 & 0 & 0\\
 &  &  & random & 4 & 2 & 2 & 2 & 2 & 0\\
 &  &  & layer-matched & 2 & 2 & 4 & 2 & 2 & 0\\
 &  & restore & top & 0 & 0 & 0 & 0 & 0 & 0\\
 &  &  & random & 0 & 0 & 0 & 0 & 0 & 0\\
 &  &  & layer-matched & 0 & 0 & 0 & 0 & 0 & 0\\
\midrule
Nemotron-3-Nano & \textsc{full} & ablate & top & 100 & 100 & 100 & 100 & 100 & 100\\
 &  &  & random & 100 & 100 & 100 & 100 & 100 & 100\\
 &  &  & layer-matched & 100 & 100 & 100 & 100 & 100 & 100\\
 &  & restore & top & 0 & 0 & 0 & 0 & 0 & 0\\
 &  &  & random & 0 & 0 & 0 & 0 & 0 & 0\\
 &  &  & layer-matched & 0 & 0 & 0 & 0 & 0 & 0\\
 & \textsc{sys} & ablate & top & 0 & 0 & 0 & 0 & 0 & 0\\
 &  &  & random & 0 & 0 & 0 & 0 & 0 & 0\\
 &  &  & layer-matched & 0 & 0 & 0 & 0 & 0 & 0\\
 &  & restore & top & 0 & 0 & 0 & 0 & 0 & 0\\
 &  &  & random & 0 & 0 & 0 & 0 & 0 & 0\\
 &  &  & layer-matched & 0 & 0 & 0 & 0 & 0 & 0\\
\bottomrule
\end{tabular}
\end{table}

\section{Encoding Is Not Control}
\label{sec:encoding}

\begin{figure}[tbp]
\centering
\includegraphics[width=0.62\linewidth]{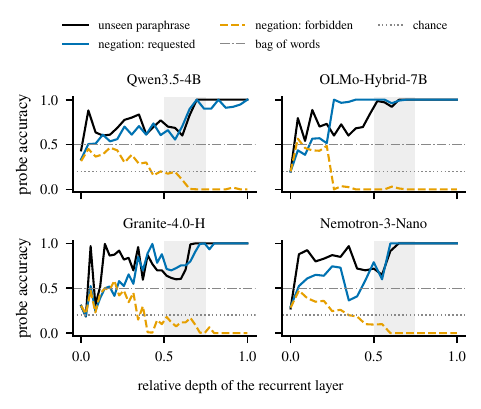}
\caption{\textbf{The state encodes the requested language, not the languages mentioned, in every probed model.} Accuracy of linear probes on the recurrent state, by depth, on unseen instruction templates and on negations (``Do not reply in $X$. Reply in $L$ instead.''); requested $=L$, forbidden $=X$. 200 held-out examples per point; shaded: third quarter. Dash-dot: bag-of-words baseline on negations; dotted: chance.}
\label{fig:probes}
\end{figure}

\paragraph{Probes decode the request, not the words.} Trained on three templates, probes on the state of the last recurrent layer classify unseen templates and negations at 100\% [98.1, 100] in Qwen3.5-4B, OLMo, Granite and Nemotron, and predict the forbidden language in 0\% of negations (\cref{fig:probes}). A bag-of-words classifier reaches 50\% on negations, since both languages appear, and shuffled labels give 13--24\%. Early layers are lexical: up to the middle of the stack the probe confuses the requested and forbidden language, and the separation appears in the third quarter. Granite encodes the request as cleanly as Qwen3.5-4B, although it follows its state in only 0.2\% of language conflicts (\cref{sec:regimes}), and the probe decodes the negation template ``Do not reply in $X$. Reply in $L$ instead.'' even though the models themselves follow it in only 20--38\% of episodes (Granite, Nemotron, Qwen3.5-4B). A linearly decodable rule is thus neither sufficient nor necessary evidence that the model acts on it \citep{elazar2021amnesic}.

\paragraph{Storing is not using.} The conflict cells show where a rule is \emph{stored}; eviction shows whether the model can still \emph{use} it once the rule tokens are gone from the KV, with the state and the later KV as its only traces (\cref{app:storeuse}). Qwen3.5-2B stores French, German and Spanish in 100\% of conflicts but uses none once the system KV is evicted (0 of 900 rows), the cooperative regime seen in \cref{fig:regimes}. Qwen3.5-4B uses French (100\%) and Italian (99\%) but Spanish in only 7\% of 240 rows, although Spanish is stored as firmly (120/120), flips with the same third quarter, and is written into the same heads as French: grafting the top two heads turns Portuguese into Spanish in every held-out episode with the prompt visible, but without the prompt even 64 grafted heads yield Spanish in at most 1 of 10. At 9B, Spanish is used in 72\%. Nemotron stores French in 100\% of conflicts and never uses it. Forget gates do not explain the split: Nemotron keeps as many long-memory heads as Qwen3.5 (34\% overall, 35\% in the third quarter; \cref{app:gates}).

\paragraph{Formulation changes the regime.} We write the pirate persona in three ways of equal length: an instruction (``Always talk like a pirate''), a description (``You are Captain Atlas, an old pirate who sailed the seven seas and still speaks like one'') and a demonstration (an example reply), and score replies with a pirate lexicon (30 episodes per cell, five models). The instruction is KV-dominant in four models (KV alone 100\%, state alone 0\%) and cooperative in Qwen3.5-2B. The description is followed with the intact cache by Qwen3.5-4B (100\%), Granite (100\%) and OLMo (93\%), but by neither channel alone (0\% for state only and KV only in every model), so $\mathcal{I}$ equals $F_{11}$: the same persona becomes cooperative once it is described rather than commanded (\cref{fig:regimes}). Only Granite follows the demonstration (100\%), also cooperatively. In every model except Qwen3.5-2B the contrary capitals instruction in the KV wins the conflict cells, and with the system span evicted no formulation survives (0--7\%). This reconciles our results with \citet{afendulev2026recalls}, who find that a described persona travels through the state: the state is needed for it, but not sufficient.

\subsection{Storing versus Using}\label{app:storeuse}
\begin{figure}[tbp]
\centering
\includegraphics[width=0.55\textwidth]{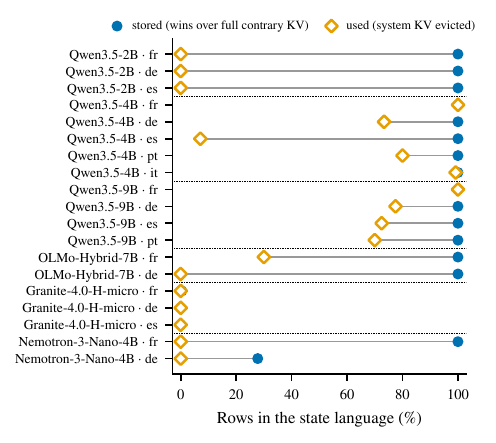}
\caption{\textbf{Models can store the requested language in their state and still be unable to use it without the prompt.} Per model and state language: ``stored'' = share of conflict rows with the full KV that follow the state's language; ``used'' = share of rows in the state's language once the system span is evicted from attention layers. Rows: 40--540 per point.}
\label{fig:storeuse}
\end{figure}

A rule is \emph{stored} in the state if the state wins conflicts against a contrary KV, and \emph{used} if the state alone produces it once the system span is evicted. \Cref{fig:storeuse} sets the two side by side for each model and requested language.
\subsection{Forget Gates}\label{app:gates}
\begin{figure}[tbp]
\centering
\includegraphics[width=0.55\textwidth]{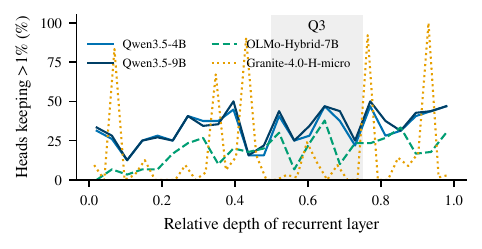}
\caption{\textbf{Qwen3.5 keeps more long-memory heads than OLMo-Hybrid and Granite, especially in the third quarter.} Share of recurrent heads per layer whose decay-only retention of the system-era state exceeds 1\% at the question (4k tokens, 3 episodes). Shaded: third quarter of recurrent layers.}
\label{fig:gates}
\end{figure}

\Cref{fig:gates} shows the retention by layer. At 4k tokens, 32--34\% of Qwen3.5 recurrent heads keep more than 1\% of the system-era state through decay alone, against 18\% in OLMo-Hybrid and 17\% in Granite; in the third quarter the shares are 33--37\%, 22\% and 5\%. Nemotron has 34\% overall and 35\% in the third quarter, but never uses a stored language, so gate statistics alone do not predict the store/use split. The decay-only retention $\exp(\sum_{t>\text{sys}} g_t)$ is an upper bound, since the delta rule can erase more.

\section{Real Instructions and a Rule-Only Pinning Policy}
\label{sec:real}

\begin{table}[tbp]
\centering
\caption{\textbf{On real system-prompt instructions, the state alone does no better than a neutral prompt.} System-IFEval (150 prompts, instructions in the system turn, 1k tokens of logs before the task): share of prompts with every instruction followed (loose IFEval grading). Cells name the sources of state and KV; \textsc{sys}: system span evicted. Last column: share of the prompts solved intact that the KV alone still solves.}
\label{tab:sifeval}
\small
\setlength{\tabcolsep}{2.5pt}
\begin{tabular}{lcccccc}
\toprule
Model & $T|T$ & \textsc{sys} & $T|N$ & $N|T$ & $N|N$ & kept by KV\\
\midrule
Qwen3.5-2B & 35 & 9 & 11 & 27 & 9 & 71\\
Qwen3.5-4B & 47 & 11 & 12 & 33 & 12 & 60\\
OLMo-Hybrid-7B & 57 & 14 & 13 & 39 & 11 & 60\\
Granite-4.0-H & 60 & 9 & 9 & 28 & 8 & 44\\
Nemotron-3-Nano & 63 & 11 & 12 & 55 & 11 & 84\\
\bottomrule
\end{tabular}
\end{table}

\paragraph{System-IFEval.} The synthetic rules are short and checkable. System-IFEval \citep{chen2025pitfalls}, in the 150-prompt subset of \citet{zhang2026authoritykv}, moves the instructions of IFEval \citep{zhou2023ifeval} (keywords, formats, lengths, cases, response languages) into the system prompt and keeps the task in the user turn; we insert 1k tokens of logs between them and grade with the official checkers. Evicting the system span drops every model to the level of a neutral prompt (\cref{tab:sifeval}), and so does the target state alone (paired difference from $N|N$ of 0 to 2 points, every 95\% upper bound at most 5 points). The target KV alone keeps 44--84\% of the prompts solved intact, and $\mathcal{I}$ is positive for Granite (0.31 [0.23, 0.39]), OLMo (0.16 [0.08, 0.24]) and Qwen3.5-4B (0.14 [0.06, 0.22]): real instructions are KV-dominant with a cooperative part. The response-language instructions behave differently from our synthetic ones: they mostly name low-resource languages (Kannada, Marathi, Swahili, Bengali), and there even Qwen3.5-4B fails with the state alone while succeeding with both channels. With one or two prompts per language this is suggestive only, but it bounds our language results to high-resource European languages.

\begin{figure}[tbp]
\centering
\includegraphics[width=\textwidth]{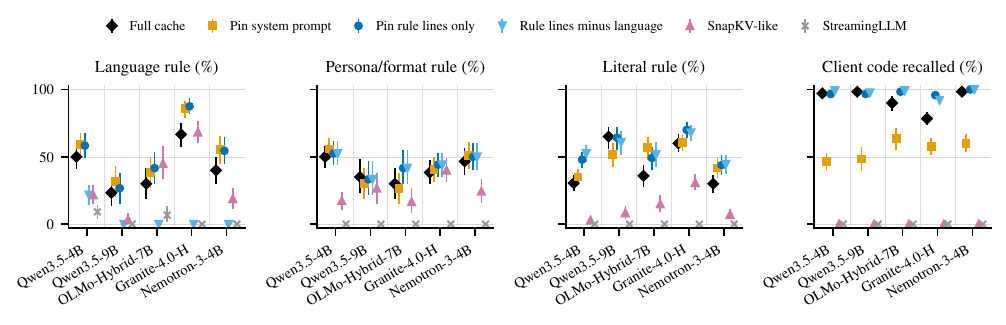}
\caption{\textbf{Pinning only the rule lines keeps the rules and the client code; relying on the state for the language does not.} Real system prompts and real SWE-agent traces, 10\% KV budget on attention layers, 1k and 4k tokens pooled. \textsc{rule-only} keeps 13--14\% of system tokens against the 59--63\% that \textsc{pin-system} fits in the budget, follows rules as often, and recalls the client code in 96--100\% of episodes against 47--63\%. Leaving the language line to the recurrent state drops the language rule to 0\% in four models and to 22\% in Qwen3.5-4B. Bars: 95\% episode-bootstrap intervals.}
\label{fig:realistic}
\end{figure}

\paragraph{Real prompts and traces.} We insert a block of three lines (a main rule, a literal rule and the client code) at the start, middle or end of real system prompts from a public library of 621 prompts \citep{rosehill2025sysprompts} (median 360 tokens), followed by a real SWE-agent \citep{yang2024sweagent} trajectory \citep{badertdinov2024sweagent} truncated to 1k or 4k tokens (15--30 episodes per cell). With the full cache, the language rule is followed in only 23--67\% of episodes and persona/format rules in 30--50\%, far below the 93--100\% of synthetic episodes. Conflicts replicate the synthetic regimes where they are decided (language follows the state in Qwen3.5-4B, 24 of 24, and the KV in Granite, 27 of 28; persona and literal rules follow the KV), but under \textsc{sys} no model follows any rule in more than 2\% of rows, Qwen3.5-4B included.

\paragraph{Pin the rules, not the persona.} At a 10\% budget we compare \textsc{pin-system}, which protects the whole system prompt as proposed for transformers \citep{zhang2026authoritykv}, with \textsc{rule-only}, which pins the three inserted lines and fills the rest by score (\cref{fig:realistic}). \textsc{rule-only} keeps 13--14\% of the system tokens against 59--63\%, follows every rule as often as \textsc{pin-system} (within the intervals), and recalls the client code in 96--100\% of episodes against 47--63\%, partly by construction since the code is pinned. A directive detector that pins every system sentence with a modal or instruction verb (21--23\% of system tokens) matches \textsc{pin-system} on rules but loses the code, which is not a directive. Leaving the language line to the state fails in every model.

\FloatBarrier
\section{Discussion}
\label{sec:discussion}

\paragraph{Regimes belong to checkpoints, not to mixers.} The same GDN mixer gives three regimes: recurrent-dominant in Qwen3.5-4B and 9B, cooperative in Qwen3.5-2B and OLMo-Hybrid, and split in Qwen3.5-0.8B. Mamba-2 gives a KV-dominant Granite and a cooperative Nemotron. Within Qwen3.5 the regime moves with size, but the checkpoints may differ in more than size, so we do not claim a scaling trend. The practical consequence is that a cache policy cannot be chosen from the architecture card; the regime has to be measured on the checkpoint that will be served.

\paragraph{Why the language?} Before the question is read, the reply language is the only synthetic rule that any model reads from its state alone. One tempting explanation is that the language is a property of every output token, but capitalisation is just as global and is never read from the state alone (KV-dominant in four models, cooperative in Qwen3.5-2B), so globality alone does not explain the split. A hypothesis we cannot test with our data is that pretraining text rewards a persistent language feature, since the language of a document is set once and then holds for thousands of tokens, while capitals, prefixes and personas plausibly carry a weaker signal of this kind. The low-resource languages of System-IFEval, which Qwen3.5-4B fails to keep with the state alone, are consistent with this reading but too few to support it.

\paragraph{The state as a selector.} Several results share one pattern. Qwen3.5-2B follows its state in every language conflict but produces no language from the state alone; the top two heads of Qwen3.5-4B switch Portuguese to Spanish while a language instruction is visible but cannot impose Spanish once the prompt is evicted; Nemotron stores French in every conflict and never uses it. In these cases the state decides between options that the KV makes available, but does not supply the rule by itself. We offer this as a description of the cooperative regime rather than a mechanism; a direct test would place an instruction for a third language in the KV and ask whether the state can still select among the three.

\paragraph{Relation to instruction drift.} In transformers, instruction drift over long dialogues has been linked to attention decay \citep{li2024instability}. Hybrids have a second channel that is not diluted by attention, and one might hope it would keep the system prompt alive. Our results bound that hope: the channel carries the language in some checkpoints and nothing else, and with real system prompts and agent traces even the full cache keeps the language rule in only 23--67\% of episodes. A recurrent state does not remove the need to protect instructions.

\section{Implications for Cache Design}

\textbf{Pin the rules in hybrids too.} Every non-language rule, and every real instruction, is read from the KV cache or from both channels, so evicting the system span erases it as in transformers \citep{chen2025pitfalls,zhang2026authoritykv}. \textbf{Do not trust the state with the language either.} Only recurrent-dominant models keep it, only for high-resource languages, only at moderate distances, and not with real prompts. \textbf{Pin the rule lines, not the whole prompt}, and pin facts the user will ask for: a detector of directives keeps rules but not facts. \textbf{Compress after the question when possible}, since rules are committed into both channels while it is read. \textbf{Test with a factorial, not with probes or swaps.} Two extra prefills and four decoding rows per rule show a checkpoint's regime; a probe would report the language as stored even in Granite, and a swap would report Qwen3.5-2B and Nemotron as recurrent-dominant.

\section{Limitations}

Our main experiments use controlled synthetic episodes, although the qualitative findings extend to longer contexts, real prompts, agent trajectories, and System-IFEval. The scope of our conclusions remains bounded by the evaluated checkpoints, instruction families, languages, and decoding settings.

Our causal interventions jointly manipulate recurrent and convolutional states, and head-level localization is restricted to selected experimental conditions. The observed differences across checkpoints cannot be attributed exclusively to architecture or model size.

Finally, the evaluation of Rule-Only is limited to known instruction boundaries and reference PyTorch implementations.
\section{Conclusion}

A hybrid model's recurrent state can encode a system-prompt rule that the model never reads from it: probes decode the requested language in every probed model, including Granite, which reads the language from its KV cache. Factorial cache surgery separates encoding from control: the reply language is read from a band of third-quarter heads in Qwen3.5-4B and 9B, needs both channels at 2B, in OLMo-Hybrid, in Nemotron and for described personas, and is read from the KV cache in Granite, while every other rule and every real System-IFEval instruction needs the KV cache. For cache design the conclusion is simple: keep the rules of the system prompt in the KV cache of hybrid models, and spend the rest of the budget on the context.

\section*{Software and Data}
Code for episodes, eviction masks, cache grafting, the factorial and head experiments, probes and all figures, together with every generated reply, is available at \url{https://anonymous.4open.science/r/hybrid-rules1/}. One script lists every run with its settings, and all figures and statistics can be rebuilt from the replies without a GPU. We use public CC-BY-4.0 data \citep{rosehill2025sysprompts,badertdinov2024sweagent,zhang2026authoritykv} and the Apache-2.0 IFEval checkers.

\section*{Broader Impact}
This paper presents work whose goal is to advance the field of machine learning. There are many potential societal consequences of our work, none of which we feel must be specifically highlighted here. One bears on safety: when a serving system evicts the system prompt from the attention cache, the guardrails written there are likely lost with the other rules: in our experiments, once the system span was evicted, no rule other than the reply language survived. Pinning the rule lines keeps them.

{\small
\bibliographystyle{plainnat}
\bibliography{references}
}

\clearpage
\appendix
\section{Factorial Contrasts}\label{app:formal}
\paragraph{Identity.} Expanding the definitions, $\Delta_S^{(1)}-\Delta_S^{(0)}=(F_{11}-F_{01})-(F_{10}-F_{00})=F_{11}-F_{10}-F_{01}+F_{00}$, and the same expansion holds for $\Delta_C^{(1)}-\Delta_C^{(0)}$; the interaction is symmetric in the two memories.
\paragraph{Estimation.} For episode $x_i$ and cell $(s,c)$ we observe $u_i(s,c)\in\{0,1\}$, and estimate $\hat F_{sc}=\frac1n\sum_i u_i(s,c)$. All cells of an episode share the same logs, fact and question, so we estimate $\hat{\mathcal I}_r=\frac1n\sum_i[u_i(1,1)-u_i(1,0)-u_i(0,1)+u_i(0,0)]$ and resample whole episodes (2{,}000 bootstrap resamples) for its 95\% interval. The per-episode contrast takes values in $\{-2,\dots,2\}$.
\paragraph{Scale.} $\mathcal{I}_r$ is defined on the rate scale and is not invariant to monotone transforms: near floor or ceiling, a logit-scale contrast can differ in sign. We therefore read regimes from the four cells, and report a teacher-forced log-probability margin as a secondary measure in the released summaries.
\paragraph{What the cells do not show.} A positive $\mathcal I_r$ means that the two cached memories together do more than the sum of their separate effects. It means that both are needed only when $F_{10}$ and $F_{01}$ both stay near $F_{00}$; it can also arise when one memory is partly sufficient alone (OLMo-Hybrid, language: state alone 61\%, $\mathcal I_r=0.38$). We therefore read regimes from the four cells, not from the sign of $\mathcal I_r$. Nor does $\mathcal I_r$ show which internal computation combines the two memories. The KV of the target context also holds what its recurrent layers committed during prefill \citep{liang2026compute}, so ``KV only'' includes that indirect path. The head ablation and restoration tests (\cref{sec:local}) and the graft after the question (\cref{sec:regimes}) narrow down where and when the combination happens.

\section{Sanity Checks}
With the full cache, masked decoding matches \texttt{generate} token for token on every model. Composing a cache from the same context on both sides reproduces the unswapped output. Contexts in a set are asserted to differ only inside the system span. In the factorial runs, the intact cache gives the same reply whether it is grafted before or after the question in 90.5--98.6\% of episodes; the differences come from bf16 rounding in the extra prefill step.

\end{document}